\documentclass[lettersize,journal]{IEEEtran}
\usepackage{amsmath,amsfonts}
\usepackage{algorithmic}
\usepackage{algorithm}
\usepackage{array}
\usepackage[caption=false,font=normalsize,labelfont=sf,textfont=sf]{subfig}
\usepackage{textcomp}
\usepackage{stfloats}
\usepackage{url}
\usepackage{verbatim}
\usepackage{graphicx}
\usepackage{cite}
\usepackage{bm}
\begin{document}

\title{Distal-Stable Beam for Continuum Robots}

\author{Ryoichi Saito, Yuya Tanaka, Yasutaka Nakashima, Motoji Yamamoto, Ayato Kanada
\thanks{This paper was produced by the IEEE Publication Technology Group. They are in Piscataway, NJ.}
\thanks{Manuscript received April 19, 2021; revised August 16, 2021.}}

\markboth{Journal of \LaTeX\ Class Files,~Vol.~14, No.~8, August~2021}%
{Shell \MakeLowercase{\textit{et al.}}: A Sample Article Using IEEEtran.cls for IEEE Journals}

\IEEEpubid{0000--0000/00\$00.00~\copyright~2021 IEEE}

\maketitle

\begin{abstract}
Continuum robots offer compliance for interaction in constrained environments, but deformation of their compliant bodies under external loads can cause substantial distal pose errors. Existing approaches to increasing distal stiffness primarily address loads applied at the tip, while the response of the distal pose to loads acting on the compliant intermediate section has received less attention. This paper presents the Distal-Stable Beam, a passive structure designed to combine intermediate compliance with distal stability through geometric coupling among two parallel rods and one convergent rod constrained by guide disks. Geometric analysis establishes distal orientation preservation under ideal rod-length constraints and derives a bound on the change in the base-to-tip direction, identifying conditions for approximately straight-line tip motion. A linearized static model incorporating the finite axial rigidity of the rods predicts the stiffness distribution along the beam. Motion capture experiments with initially straight and pre-curved configurations showed that the end-to-end direction changed by less than 1$^\circ$ under a 1.25-kg load applied at different locations. Measured stiffness ranged from 0.20 N/mm in the intermediate region to 3.17 N/mm near the distal end, yielding a 15.8-fold stiffness contrast. Finally, an actuated continuum robot incorporating this structure demonstrated extension and bending while retaining distal stability without active stiffness modulation.
\end{abstract}


\section{INTRODUCTION}
\begin{figure}[t!]
\centering
\includegraphics[width=0.95\linewidth]{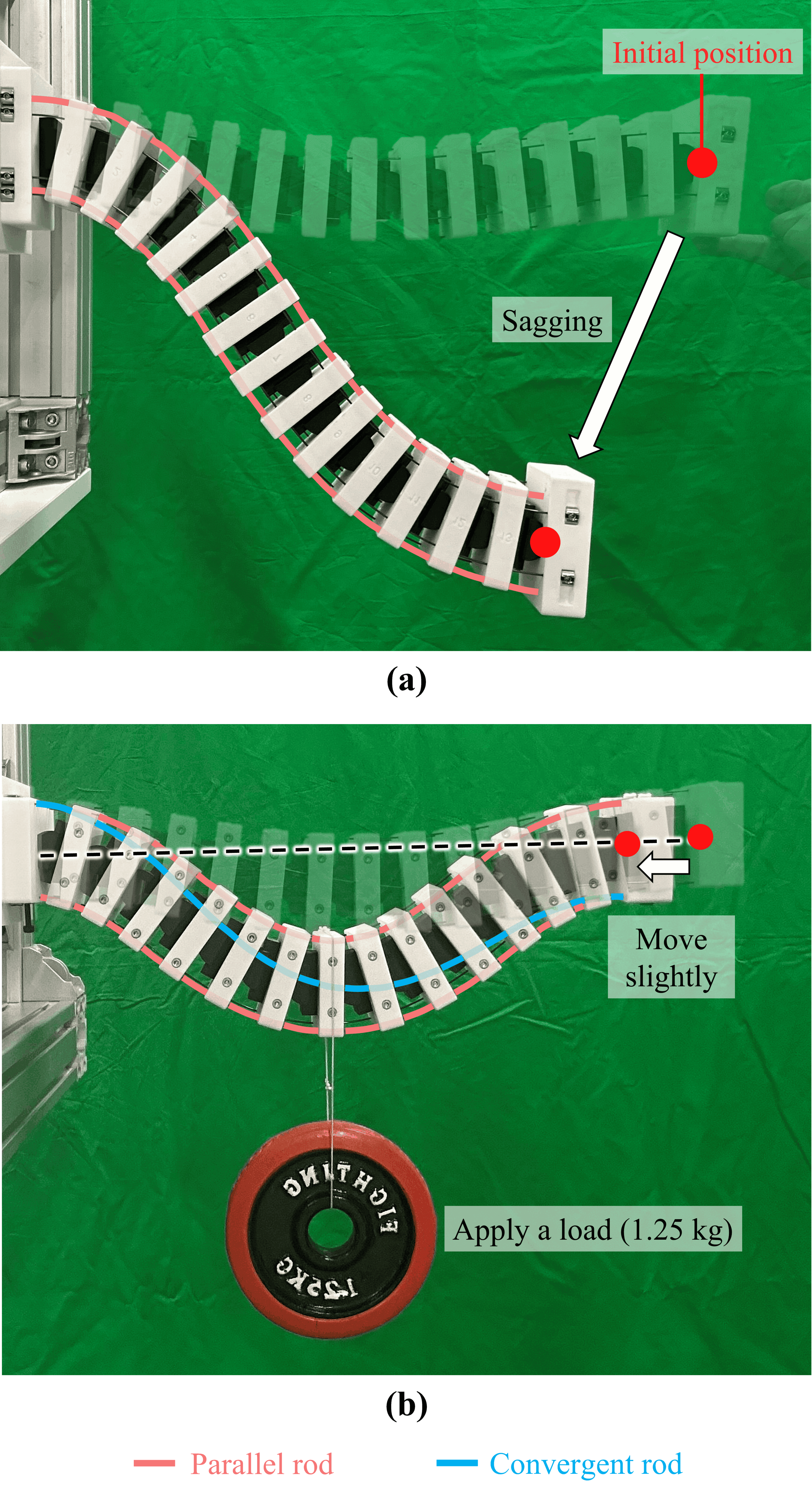}
\caption{Illustration of distal stability in continuum structures. (a) Conventional parallel-rod structure sagging under its own weight. (b) Proposed distal-stable beam under an additional 1.25-kg load. Despite substantial deformation of the intermediate section, the distal tip moves only slightly along the initial base-to-tip line (dashed line). Red and blue lines indicate the parallel and convergent rods, respectively. Note that the two panels illustrate different loading conditions.}
\label{concept}
\end{figure}

\IEEEPARstart{C}{ontinuum}
robots have emerged as a promising solution for navigating complex and constrained environments due to their inherent compliance and continuous bending capabilities~\cite{da2020challenges,dong2017development,hawkes2017soft,kim2013soft,trivedi2008soft}. Their ability to adapt their shape makes them well suited for applications ranging from minimally invasive interventions~\cite{choi2020design,dupont2009design} to compliant manipulation and safe physical interaction~\cite{liu2021vertebraic}. However, this inherent softness introduces a fundamental trade-off: significant distal pose errors often occur when the robot interacts with external obstacles or carries payloads~\cite{FAN2024102811}. This lack of distal precision under load limits their use in tasks requiring both high maneuverability and stable distal pose. Ideally, a continuum robot holding an object should maintain its end-effector pose even when external forces, such as contact with surrounding obstacles, deform its compliant body, so that the grasped object remains stable.

To address the issue of low distal stiffness, variable stiffness mechanisms have been extensively investigated, employing techniques such as jamming mechanisms~\cite{wang2024soft,fan2022novel,clark2019assessing,kim2013novel,cheng2012design} or low-melting-point materials~\cite{zhang2023bioinspired,wang2022flexible,wei2021analysis,xing2020structure,1010}. These approaches enable stiffness adjustment according to task requirements. However, they require additional mechanisms or control inputs for stiffness modulation. Thermally driven approaches additionally involve heating and cooling processes, which introduce a finite switching time~\cite{mccabe2024combining,kim2017active}. Moreover, stiffening a section can reduce its passive compliance during unexpected contact. These considerations motivate a structural approach that combines intermediate compliance with high distal stiffness without requiring a stiffness-switching process.

Another approach to enhancing stiffness involves optimizing the physical arrangement of actuation tendons or rods. The low stiffness of continuum robots primarily originates from the presence of passive deformation modes. Most existing continuum robots employ parallel actuation paths, where tendons or rods are routed parallel to the backbone centerline. When a lateral load is applied to such a structure, it typically exhibits an S-shaped deformation mode~\cite{6661461}. Because this deformation can occur even when the lengths of the actuation tendons remain unchanged, the resulting tip stiffness remains inherently low, leading to poor positioning accuracy.

Recent studies have explored structural arrangements incorporating convergent actuation paths or diagonal backbones to suppress passive S-shaped deformation modes and improve tip stiffness~\cite{10.3389/frobt.2021.629871,8606257,eisenhauer2025continuum}. However, these studies mainly address stiffness against loads applied at the tip, and the response of the distal pose to forces acting on the compliant intermediate section has received little attention. A related passive mechanism is the Fin Ray effect, which enables compliant grippers to conform adaptively to objects\cite{ali2019biologically,crooks2016fin,pfaff2011application}. However, this approach does not directly address the geometric constraints required to preserve distal orientation during intermediate-section deformation. Thus, a key challenge remains: achieving both the compliance required for safe interaction and a stable distal pose under external loading.

In this paper, we propose the Distal-Stable Beam, a passive structural element designed to combine intermediate compliance with relatively high distal stiffness (Fig.~\ref{concept}). The structure consists of two parallel rods and one convergent rod constrained by guide disks with fixed-pitch apertures. Under ideal rod-length constraints, the parallel rods preserve the distal orientation regardless of the intermediate shape. The convergent rod introduces an additional geometric constraint that enables us to analyze the conditions for approximate straight-line tip motion. Specifically, the tip remains close to the line connecting the base and the tip in the initial configuration, although small displacement along this line is possible. Accordingly, distal pose stability in this paper refers to preservation of the distal orientation together with limited transverse tip displacement, rather than a perfectly fixed tip position. This geometric coupling allows the intermediate section to deform while maintaining a comparatively stable distal pose. In addition, we develop a linearized static mechanics model incorporating the finite axial rigidity of the rods to predict the stiffness distribution along the beam.

The primary contributions of this work are summarized as follows:

\begin{itemize}
\item A geometric analysis establishing exact distal orientation invariance under ideal rod-length constraints and deriving a bound on the change in the base-to-tip direction, together with a static mechanics model of the stiffness distribution.
\item The development of a passive structural prototype and its experimental validation through motion capture and stiffness measurements.
\item The implementation of an actuated continuum robot based on the proposed architecture, enabling steerable and extensible motion with distal pose preservation.
\end{itemize}

The remainder of this paper is organized as follows. Section II presents the geometric model and derives the invariance properties underlying distal pose stability. Section III provides numerical validation of the kinematic properties. Section IV formulates a static mechanics model to evaluate the load-displacement behavior and structural stiffness distribution. Section V describes the prototype and presents experimental validation of the kinematic and static models through motion capture and stiffness measurements. Section VI demonstrates the application of the proposed principle to an actuated continuum robot and evaluates its performance. Finally, Section VII concludes the paper and discusses future directions.

\section{GEOMETRIC MODEL AND INVARIANT ANALYSIS}

\begin{figure}[t!]
\centering
\includegraphics[width=0.95\linewidth]{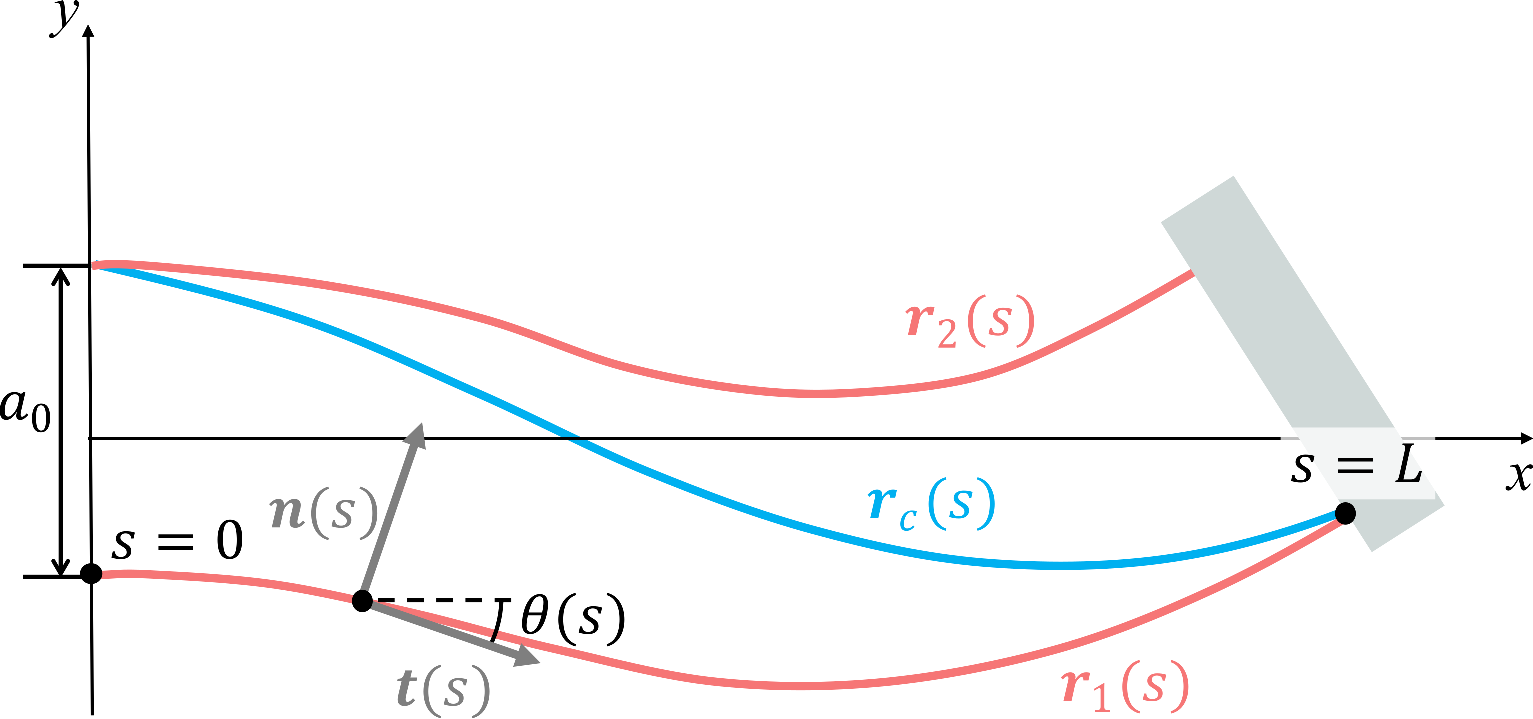}
\caption{Geometric model of the distal-stable beam.}
\label{graph}
\end{figure}

The proposed structure consists of two parallel rods and one convergent rod. Each rod is assumed to be inextensible, and the relative rod positions at each cross-section are structurally constrained. This section examines how these geometric constraints preserve the distal pose during deformation.

We first describe the rods as planar geometric offset curves. We then derive preservation of the distal orientation from the rod-length constraints. Finally, we analyze the tip position using the tangent angle averaged over the entire arc length and identify the conditions under which approximate straight-line tip motion occurs.

\subsection{Geometric Model}
The geometric relationship of the three rods constituting the structure is shown in Fig.~\ref{graph}. In this model, the shape of each rod is defined using a reference arc-length parameter $s \in [0, L]$ as follows:

\noindent \textbf{First Parallel Rod $\bm{r}_1(s)$:} The reference curve of the structure.
\begin{equation}
\bm{r}_1(s) = [x(s), y(s)]^T
\end{equation}
The tangent angle at each point on $\bm{r}_1(s)$ is $\theta(s)$, with the unit tangent vector $\bm{t}(s)$, unit normal vector $\bm{n}(s)$, and curvature defined as $\kappa(s) = d\theta/ds$. The boundary conditions are $\bm{r}_1(0)=(0,-\frac{a_0}{2})$ and $\theta(0)=0$.

\noindent \textbf{Second Parallel Rod $\bm{r}_2(s)$:} A rod that maintains a constant normal distance $a_0 \ (a_0>0)$ from the first parallel rod.
\begin{equation}
\bm{r}_2(s) = \bm{r}_1(s) + a_0 \bm{n}(s)
\end{equation}

\noindent \textbf{Convergent Rod $\bm{r}_c(s)$:} A rod whose normal distance from the first parallel rod decreases linearly from $a_0$ at the base to $0$ at the tip.
\begin{equation}
\bm{r}_c(s) = \bm{r}_1(s) + a_0 \left(1 - \frac{s}{L}\right) \bm{n}(s)
\end{equation}

\subsection{Invariant Derivation from Length Constraints}
We define $L_1, L_2$, and $L_c$ as the total lengths of the first parallel rod $\bm{r}_1(s)$, the second parallel rod $\bm{r}_2(s)$, and the convergent rod $\bm{r}_c(s)$, respectively, over the interval $s \in [0, L]$. Since $\bm{r}_1(s)$ is parameterized by the arc length $s$, its total length is inherently $L_1 = L$. With $L_1$, $L_2$, and $L_c$ held constant, we derive exact preservation of the distal orientation and approximate preservation of the tangent angle averaged over the entire arc length.

\vspace{\baselineskip}
\noindent Exact invariant: Preservation of the distal orientation

We calculate the length $L_2$ of the second parallel rod. The derivative of the offset curve $\bm{r}_2(s)$ with respect to the arc length $s$ is expressed using the Frenet-Serret formulas as follows:
\begin{equation}
\frac{d\bm{r}_2(s)}{ds} = \frac{d\bm{r}_1(s)}{ds} + a_0 \frac{d\bm{n}(s)}{ds} = (1 - a_0 \kappa(s))\bm{t}(s)
\end{equation}
Assuming $1-a_0\kappa(s)>0$ throughout the curve, the norm of the derivative is $1-a_0\kappa(s)$. Therefore, $L_2$ is given by
\begin{equation}
L_2 = \int_0^L (1 - a_0 \kappa(s)) ds = L - a_0 (\theta(L) - \theta(0))
\end{equation}
Solving for the tip angle $\theta(L)$ with $\theta(0)=0$ yields:
\begin{equation}
\theta(L) = \frac{L - L_2}{a_0}
\end{equation}
Since $L, L_2, a_0$ are all constants, $\theta(L)$ is invariant. Thus, the constraint of the parallel rod fixes the tip angle regardless of the intermediate shape.

\vspace{\baselineskip}
\noindent Approximate invariant: Preservation of the average tangent angle

The length $L_c$ of the convergent rod $\bm{r}_c(s)$ is calculated. Its derivative with respect to arc length is expanded as:
\begin{align}
\frac{d\bm{r}_c(s)}{ds} &= \frac{d\bm{r}_1(s)}{ds} - \frac{a_0}{L}\bm{n}(s) + a_0\left(1-\frac{s}{L}\right)\frac{d\bm{n}(s)}{ds} \nonumber \\
&= \left( 1 - a_0\left(1-\frac{s}{L}\right)\kappa(s) \right)\bm{t}(s) - \frac{a_0}{L}\bm{n}(s)
\end{align}
Thus, $L_c$ is the integral of the norm:
\begin{equation}
L_c = \int_0^L \sqrt{ \left( 1 - a_0\left(1-\frac{s}{L}\right)\kappa(s) \right)^2 + \left(\frac{a_0}{L}\right)^2 } ds
\label{eq:L_c1}
\end{equation}
To obtain a first-order approximation of the length constraint, we expand the integrand in Eq.~(\ref{eq:L_c1}) about $\kappa(s)=0$. We consider configurations satisfying
\begin{equation}
    \left|a_0\left(1-\frac{s}{L}\right)\kappa(s)\right|\ll1
\end{equation}
throughout the curve and neglect terms quadratic and higher in this dimensionless quantity. This gives
\begin{equation}
L_c \approx \sqrt{L^2+a_0^2} - \frac{a_0 L}{\sqrt{L^2+a_0^2}} \int_0^L \left(1-\frac{s}{L}\right)\kappa(s) ds
\end{equation}
Applying integration by parts to the integral term with $\kappa(s) = d\theta/ds$ and $\theta(0)=0$:
\begin{equation}
L_c \approx \sqrt{L^2+a_0^2} - \frac{a_0}{\sqrt{L^2+a_0^2}} \int_0^L \theta(s) ds
\label{eq:L_c}
\end{equation}
We define the average tangent angle as
\begin{equation}
    \bar{\theta}=\frac{1}{L}\int_0^L\theta(s)\,ds.
\end{equation}
Equation~(\ref{eq:L_c}) can then be rearranged as
\begin{equation}
    \bar{\theta}\approx
    \frac{\sqrt{L^2+a_0^2}}{a_0L}
    \left(\sqrt{L^2+a_0^2}-L_c\right).
\end{equation}
The right-hand side depends only on the fixed lengths $L$ and $L_c$ and the offset distance $a_0$. Thus, the average tangent angle is preserved within the first-order approximation.

\subsection{Mechanism of Distal Pose Preservation}

The parallel-rod length constraint preserves the distal orientation, while the convergent-rod length constraint preserves the average tangent angle under the first-order approximation derived above. To characterize the resulting tip motion, we evaluate the change in the direction of the end-to-end vector.

Using the average tangent angle $\bar{\theta}$ defined above,
we define the local angular deviation from this direction as
\begin{equation}
    \delta(s)=\theta(s)-\bar{\theta}.
\end{equation}
By the definition of $\bar{\theta}$,
\begin{equation}
    \int_0^L\delta(s)\,ds=0.
    \label{eq:zero_mean_deviation}
\end{equation}

To show that the tip moves in the vicinity of the mean tangent direction $\bar{\theta}$, we evaluate the deviation of the end-to-end vector $\bm{p} = \bm{r}_1(L) - \bm{r}_1(0)$ from this direction. Specifically, we resolve $\bm{p}$ into components parallel ($X_{\parallel}$) and perpendicular ($Y_{\perp}$) to the direction specified by $\bar{\theta}$:
\begin{equation}
    X_{\parallel}=\int_0^L\cos\delta(s)\,ds,
    \qquad
    Y_{\perp}=\int_0^L\sin\delta(s)\,ds.
    \label{eq:tip_components}
\end{equation}
For sufficiently small $\delta(s)$, we use Taylor expansions of the trigonometric functions in Eq.~(\ref{eq:tip_components}) about $\delta=0$ to approximate $X_{\parallel}$ through second order and $Y_{\perp}$ through third order as follows:
\begin{equation}
\begin{aligned}
    X_{\parallel}
    &\approx L-\frac{1}{2}\int_0^L\delta(s)^2\,ds,\\
    Y_{\perp}
    &\approx \int_0^L\delta(s)\,ds-\frac{1}{6}\int_0^L\delta(s)^3\,ds\\
    &=-\frac{1}{6}\int_0^L\delta(s)^3\,ds.
\end{aligned}
\label{eq:tip_components_taylor}
\end{equation}
The linear term in $Y_{\perp}$ vanishes because $\int_0^L\delta(s)\,ds=0$. Thus, the leading correction to $X_{\parallel}$ is quadratic in $\delta(s)$, whereas the leading contribution to $Y_{\perp}$ is cubic. This explains why the end-to-end vector remains close to the mean tangent direction for sufficiently small angular deviations.

We next use inequalities to bound the end-to-end direction change without using the trigonometric approximations above. Let $\delta_{\max}$ be a common upper bound on $|\delta(s)|$ in the initial and deformed configurations. We assume $\delta_{\max}<\pi/2$ to guarantee that $X_{\parallel}>0$. Applying Eq.~(\ref{eq:zero_mean_deviation}) and the inequality $|\sin u-u|\leq |u|^3/6$ to the expression for $Y_{\perp}$ in Eq.~(\ref{eq:tip_components}) yields
\begin{align}
    |Y_{\perp}|
    &=\left|
        \int_0^L[\sin\delta(s)-\delta(s)]\,ds
      \right| \nonumber\\
    &\leq\frac{1}{6}\int_0^L|\delta(s)|^3\,ds
    \leq\frac{L\delta_{\max}^3}{6}.
\end{align}
Since
\begin{equation}
    X_{\parallel}\geq L\cos\delta_{\max}>0,
\end{equation}
the component ratio satisfies
\begin{equation}
    \frac{|Y_{\perp}|}{X_{\parallel}}
    \leq
    \frac{\delta_{\max}^3}{6\cos\delta_{\max}}.
    \label{eq:component_ratio_bound}
\end{equation}

Let $\phi$ denote the direction of the end-to-end vector, and let the subscript $0$ denote the initial configuration. The end-to-end direction is
\begin{equation}
    \phi=\bar{\theta}
    +\arctan\left(\frac{Y_{\perp}}{X_{\parallel}}\right).
\end{equation}
Therefore, its change from the initial configuration,
$\Delta\phi=\phi-\phi_0$, is
\begin{align}
    \Delta\phi
    &=\Delta\bar{\theta}
    +\arctan\left(\frac{Y_{\perp}}{X_{\parallel}}\right)
    \nonumber\\
    &\quad
    -\arctan\left(
        \frac{Y_{\perp,0}}{X_{\parallel,0}}
    \right),
\end{align}
where $\Delta\bar{\theta}=\bar{\theta}-\bar{\theta}_0$. Taking the absolute value of both sides and applying the triangle inequality to the right-hand side, then using Eq.~(\ref{eq:component_ratio_bound}) to bound the absolute value of each arctangent term, yields
\begin{equation}
    |\Delta\phi|
    \leq
    |\Delta\bar{\theta}|
    +2\arctan\left(
        \frac{\delta_{\max}^3}{6\cos\delta_{\max}}
    \right).
    \label{eq:chord_angle_bound}
\end{equation}

Within the first-order rod-length approximation,
$\Delta\bar{\theta}=0$.
Equation~(\ref{eq:chord_angle_bound}) therefore shows that $|\Delta\phi|$ is small when $\delta_{\max}$ is sufficiently small. If the average tangent angle changes beyond the first-order approximation, this change contributes to the bound through the term $|\Delta\bar{\theta}|$. Thus, the tip approximately follows the line connecting the initial base and tip positions when both contributions are small.

\section{NUMERICAL VALIDATION OF KINEMATIC PROPERTIES}

\begin{figure}[t!]
\centering
\includegraphics[width=0.95\linewidth]{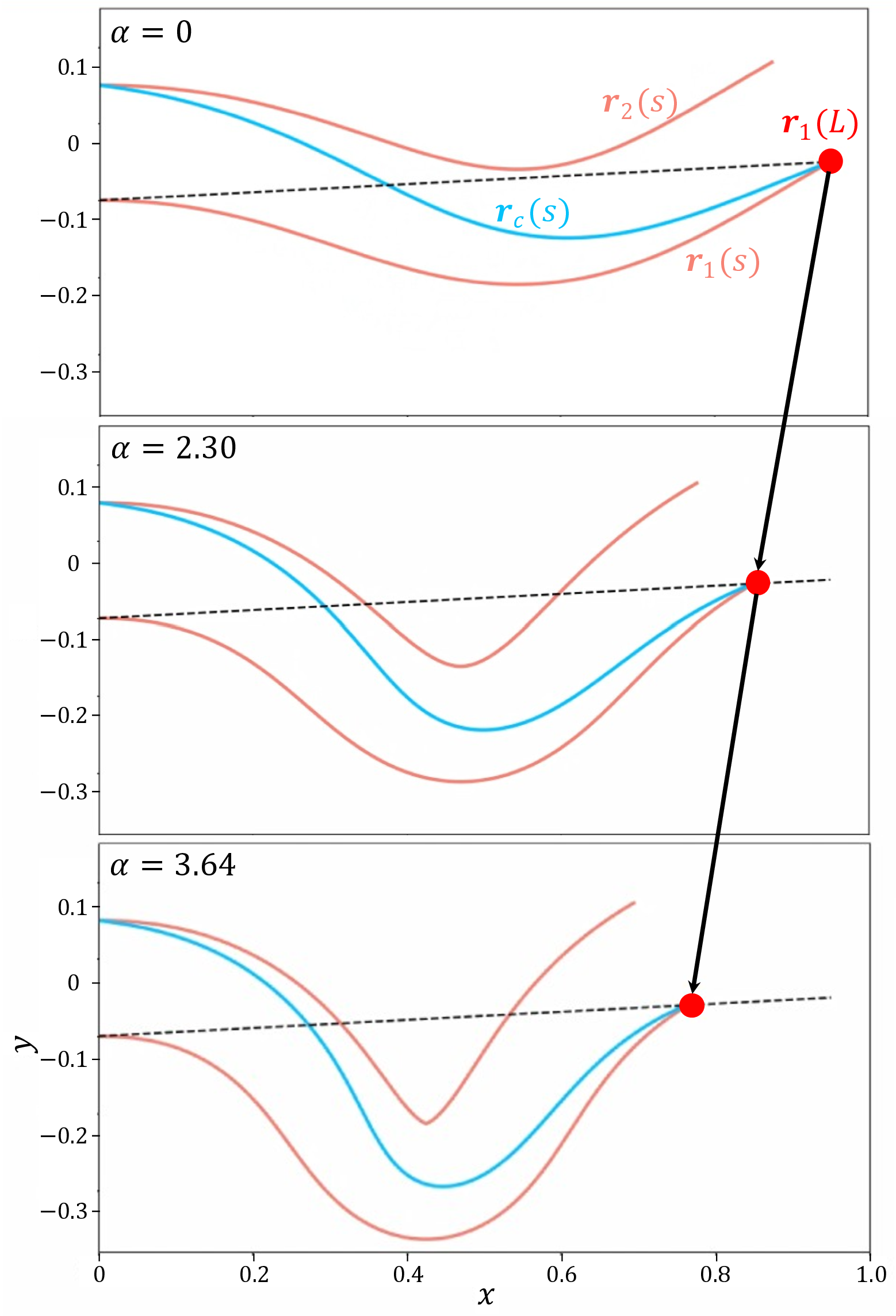}
\caption{Numerical simulation of rod deformation under increasing deformation amplitudes, showing distal orientation preservation and approximately linear tip motion.}
\label{animation}
\end{figure}

\begin{table}[t!]
    \centering
    \caption{Numerically evaluated rod lengths, tip angle, and end-to-end angle change at different deformation amplitudes.}
    \begin{tabular}{cccccc}
        $\alpha$ & $L_1$ & $L_2$ & $L_c$ & $\theta(L)$ [$^\circ$] & $\Delta\phi$ [$^\circ$]\\ \hline
        0 &   $1.00$ &   $0.92$ &   $1.01$ &        $30.0$ &       $0.00$\\
      2.30 &   $1.00$ &   $0.92$ &   $1.01$ &        $30.0$ &       $0.05$\\
      3.64 &   $1.00$ &   $0.92$ &   $1.01$ &        $30.0$ &       $0.17$\\ \hline
    \end{tabular}
    \label{tab1}
\end{table}

To numerically examine distal pose preservation predicted by the geometric analysis in Section II, we simulate rod deformation using Python. We represent the curvature distribution using a truncated Fourier series to describe different deformation shapes, and use singular value decomposition (SVD) to obtain a deformation direction satisfying the two integral constraints derived from the first-order geometric model. We then vary the deformation amplitude and evaluate the rod lengths, tip angle, and end-to-end angle change $\Delta\phi$.

\subsection{Curvature Parameterization via Fourier Series}
The curvature $\kappa(s)$ of the reference curve $\bm{r}_1(s)$ is parameterized by a truncated Fourier series using basis functions $\bm{B}(s)$:
\begin{equation}
\kappa(s) = \sum_{n=1}^{M} \left( a_n \cos\frac{n \pi s}{L} + b_n \sin\frac{n \pi s}{L} \right) = \bm{C}^T \bm{B}(s)
\label{kappa}
\end{equation}
where $\bm{C}\in\mathbb{R}^{2M}$ is the coefficient vector. We set $M=3$, as this was sufficient to represent the deformation shapes considered in this simulation and numerically confirm distal pose preservation. We use a pre-curved initial configuration to examine distal pose preservation beyond the initially straight case. With the base conditions $\bm{r}_1(0)=[0,-a_0/2]^T$ and $\theta(0)=0$, the coefficients of the initial curvature $\kappa_0(s)$ are determined by least-squares optimization with a regularization term on the coefficients to approximately match a prescribed tip position and tip angle.

\subsection{Length-Constrained Deformation Model}
Following the first-order geometric model in Section II, we impose two integral constraints that preserve the distal angle and the average tangent angle:
\begin{enumerate}
    \item $\int_0^L \kappa(s) ds = \text{const.}$ (Invariance of distal angle)
    \item $\int_0^L s \kappa(s) ds = \text{const.}$ (Invariance of the first moment, related to average angle)
\end{enumerate}

Let the fluctuation of curvature during deformation be $\delta\kappa(s) = \bm{c}^T \bm{B}(s)$,
where $\bm{c}$ is the coefficient vector of the curvature variation, distinct from the coefficient vector $\bm{C}$ describing the current curvature distribution in Eq.~(\ref{kappa}). To preserve the two curvature integrals, the variation must satisfy

\begin{equation}
\int_0^L \delta\kappa(s) ds = \sum_{i=1}^{2M} c_i \int_0^L B_i(s) ds = 0 
\end{equation}
\begin{equation}
\quad \int_0^L s \delta\kappa(s) ds = \sum_{i=1}^{2M} c_i \int_0^L s B_i(s) ds = 0
\end{equation}
This can be written in matrix form as $\bm{A} \bm{c} = \bm{0}$, where the elements of $\bm{A} \in \mathbb{R}^{2 \times 2M}$ consist of the integrals of the basis functions. A non-trivial coefficient vector $\bm{c}_0$ satisfying this can be calculated as the nullspace of $\bm{A}$ using SVD. This $\bm{c}_0$ defines a deformation direction that preserves both curvature integrals. By continuously updating the curvature as $\kappa(s) = \kappa_0(s) + \alpha \bm{c}_0^T \bm{B}(s)$ with a deformation parameter $\alpha$, we generated deformation animations that approximately satisfy the geometric constraints.

\subsection{Validation Results}
Fig.~\ref{animation} and Table \ref{tab1} show the calculated results as the parameter $\alpha$ is varied. Despite large intermediate deformations, the lengths of each curve and the distal angle $\theta(L)$ remained approximately constant. The tip remained close to the line connecting the base and the initial tip position, as indicated by the dotted line in Fig.~\ref{animation}. For the cases listed in Table~\ref{tab1}, the end-to-end angle change $\Delta\phi$ was at most $0.17^\circ$. These results support preservation of the distal orientation and approximate straight-line tip motion in the tested deformation sequence.

\section{STATIC MECHANICS MODEL}

\begin{figure}[t!]
\centering
\includegraphics[width=0.95\linewidth]{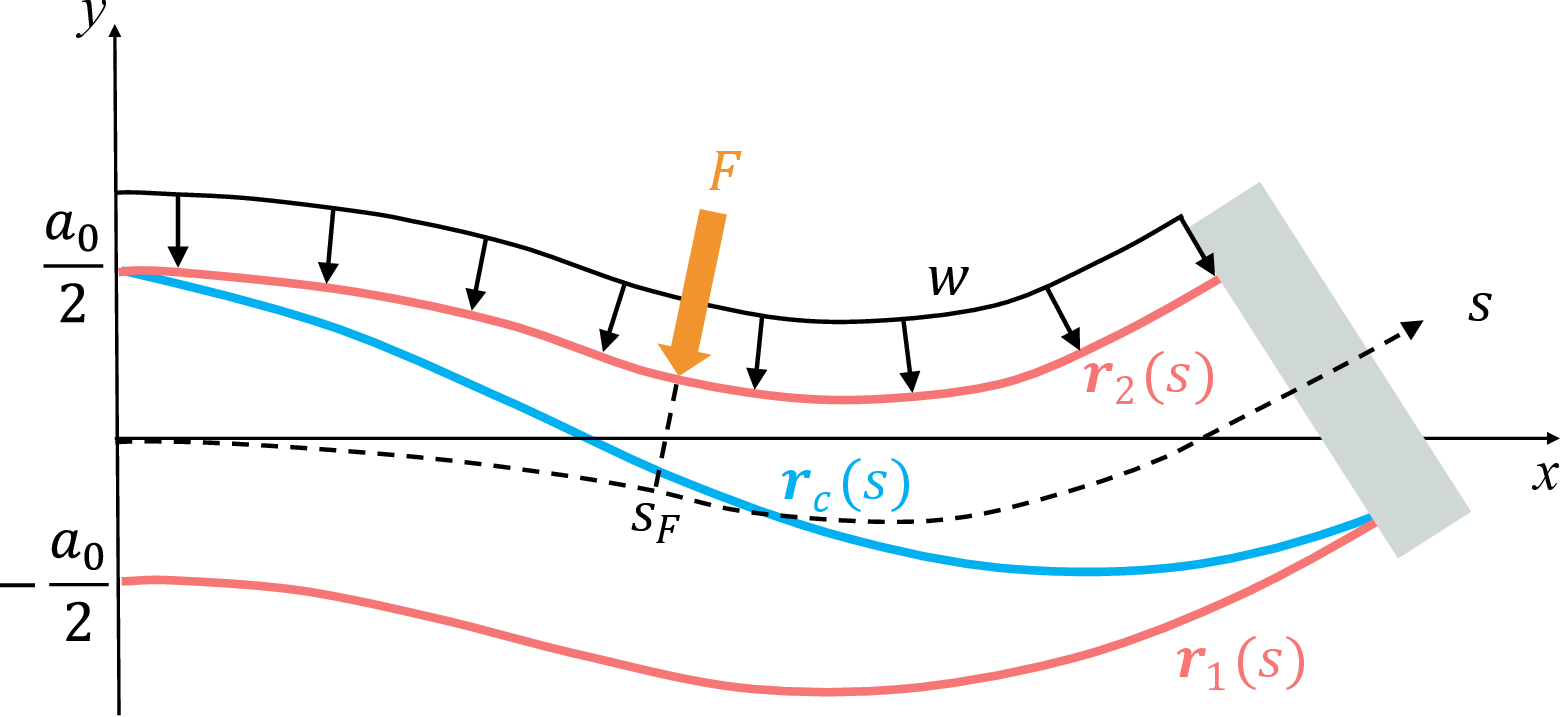}
\caption{Static mechanics model of the distal-stable beam.}
\label{static_model}
\end{figure}

The geometric model and numerical validation in the preceding sections demonstrated distal pose preservation under rod-length
constraints. However, these geometric constraints alone cannot determine how the structure deforms under external loading. Moreover, while the geometric model assumes inextensible rods, actual rods undergo axial extension and compression under load. We therefore incorporate their finite axial rigidity ($EA$) into the mechanics model to account for the restoring moments generated by these axial deformations and their coupling with bending.

In this section, we derive a linearized static mechanics model to evaluate the load-displacement relationship and position-dependent stiffness of the structure. The model incorporates rod bending and finite axial rigidity, with the coordinate $s \in [0,L]$ measured along the reference configuration. Changes in curvature and load moment arms are evaluated using linearized approximations.

Let $y_0(s)$ denote the reference shape before the application of self-weight and the concentrated load, and let $y(s)$ denote the equilibrium shape under these loads. The relative deflection is defined as
\begin{equation}
    v(s) = y(s)-y_0(s).
\end{equation}
Thus, $v(s)$ includes the effects of both self-weight and the concentrated load. Within the linearized bending approximation, $v''(s)$ represents the curvature change relative to the reference configuration. The additional displacement caused by the concentrated load is evaluated relative to the self-weight equilibrium, as defined in Section IV-D.

\subsection{Formulation of Static Equilibrium Equations}
We consider the static equilibrium state when a uniform distributed load $w$ (representing the self-weight) and a vertical concentrated load $F$ acting on a specific intermediate point $s_F$ are applied to the structure (Fig.~\ref{static_model}). In the following mathematical formulation, $s_F$ is treated as a given constant parameter that defines the specific loading condition. Although the resulting relative deflection profile $v(s)$ and all internal restoring moments fundamentally depend on this load position $s_F$, their explicit parameterization by $s_F$ is omitted for brevity during the integration with respect to the spatial variable $s$.

Under the linearized bending approximation, the curvature change is approximated by $v''(s)$ and is related to the resultant bending moment through the equivalent bending rigidity $EI$. Establishing a Cartesian coordinate system where the x-axis is positive to the right and the y-axis is positive upwards, the downward loads mathematically induce a negative deflection ($v < 0$). The ordinary differential equation governing $v(s)$ is thus given by the static equilibrium of the self-weight moment $M_w(s)$, the parameterized external load moment $M_F(s)$, the restoring moment generated by the parallel rods $M_p(s)$, and the restoring moment from the convergent rod $M_c(s)$:

\begin{equation}
    EI v''(s) = M_w(s) + M_F(s) + M_p(s) + M_c(s)
    \label{eq:beam_equation}
\end{equation}
where $EI$ is the equivalent baseline bending stiffness.
\begin{equation}
    M_w(s) = -\frac{w}{2}(L - s)^2
\end{equation}
\begin{equation}
    M_F(s) = 
    \begin{cases} 
        -F(s_F - s) & (0 \le s \le s_F) \\ 
        0 & (s_F \le s \le L) 
    \end{cases}
    \label{eq:moment_F}
\end{equation}

As a cantilever structure, the beam is perfectly fixed at the base ($s = 0$), yielding the clamped boundary conditions of zero deflection and slope:
\begin{equation}
    v(0) = 0, \quad v'(0) = 0
\end{equation}

\subsection{Derivation of Rod Axial Forces and Restoring Moments}
The internal restoring moments $M_p(s)$ and $M_c(s)$ are generated by the axial force of the rods sliding through the guide disks. Under the assumption of small strains within the rods, the kinematic length changes are determined by integrating the curvature change $v''(s)$ multiplied by the offset distance from the neutral axis, using the boundary conditions $v(0) = 0$ and $v'(0) = 0$. According to Hooke's law, the axial force in each rod is proportional to this length change, and the resulting restoring moment is the product of the axial force and the local moment arm.

First, we derive the restoring moment $M_p(s)$ generated by the parallel rods $\bm{r}_1$ and $\bm{r}_2$. $\bm{r}_1$ and  $\bm{r}_2$ are located at a constant offset of $\mp a_0/2$ from the neutral axis. Using the offset positions, the respective extensions $\Delta L_1$  and $\Delta L_2$ are calculated by integrating the curvature change $v''(s)$ as:
\begin{equation}
    \Delta L_1 = -\int_0^L \left(-\frac{a_0}{2}\right) v''(s) ds = \frac{a_0}{2} v'(L)
\end{equation}
\begin{equation}
    \Delta L_2 = -\int_0^L \frac{a_0}{2} v''(s) ds = -\frac{a_0}{2} v'(L)
\end{equation}
Applying Hooke's law with the tensile stiffness $E_pA_p$ and the initial length $L$, the uniform axial force in each rod is $T_1 = \frac{E_pA_p}{L}\Delta L_1$ and $T_2 = \frac{E_pA_p}{L}\Delta L_2$. The resulting restoring moment $M_p$ around the neutral axis is obtained by multiplying each axial force by its respective moment arm:

\small{
\begin{align}
    M_p(s) &= T_1 \left(-\frac{a_0}{2}\right) + T_2 \left(\frac{a_0}{2}\right) \nonumber \\
    &= \frac{E_pA_p}{L}\left( \frac{a_0}{2} v'(L) \right)\left(-\frac{a_0}{2}\right) + \frac{E_pA_p}{L}\left( -\frac{a_0}{2} v'(L) \right)\left(\frac{a_0}{2}\right) \nonumber \\
    &= -\frac{E_pA_p a_0^2}{2L} v'(L)
\end{align}
}
By defining a structural constant $k_p = \frac{E_pA_p a_0^2}{2L}$, this is concisely expressed as $M_p(s) = -k_p v'(L)$.

Next, we derive the restoring moment $M_c(s)$ generated by the convergent rod $\bm{r}_c$. $\bm{r}_c$ has a spatially varying offset distance $y_c(s) = a_0(1/2-s/L)$. Its extension $\Delta L_c$ is calculated as:
\begin{align}
    \Delta L_c &= -\int_0^L y_c(s) v''(s) ds \nonumber \\
    &= -\int_0^L a_0\left(\frac{1}{2} - \frac{s}{L}\right) v''(s) ds \nonumber \\
    &= a_0 \left( \frac{v'(L)}{2} - \frac{v(L)}{L} \right)
\end{align}
We define a kinematic parameter $C_c = \frac{v'(L)}{2} - \frac{v(L)}{L}$ for brevity, giving $\Delta L_c = a_0 C_c$. Given that the geometric initial length of this rod is $L_{c0} = \sqrt{L^2 + a_0^2}$ and its tensile stiffness is $E_cA_c$, the uniform axial force is $T_c = \frac{E_cA_c}{\sqrt{L^2 + a_0^2}} \Delta L_c$. The restoring moment $M_c(s)$ at an arbitrary cross-section $s$ is obtained by multiplying this axial force by the local moment arm $y_c(s)$:
\begin{align}
    M_c(s) &= T_c \cdot y_c(s) \nonumber \\
    &= \left( \frac{E_cA_c}{\sqrt{L^2 + a_0^2}} (a_0 C_c) \right) \cdot a_0\left(\frac{1}{2} - \frac{s}{L}\right) \nonumber \\
    &= -\frac{E_cA_c a_0^2}{\sqrt{L^2 + a_0^2}} C_c \left(\frac{s}{L} - \frac{1}{2}\right)
\end{align}
By defining a constant $k_c = \frac{E_cA_c a_0^2}{\sqrt{L^2 + a_0^2}}$, this is expressed as $M_c(s) = -k_c C_c \left(\frac{s}{L} - \frac{1}{2}\right)$.

\subsection{Analytical Solution of the Deflection Curve}

Substituting the derived moments into Eq.~(\ref{eq:beam_equation}) and integrating twice with respect to $s$ under the aforementioned clamped boundary conditions ($v(0) = 0$, $v'(0) = 0$), we obtain the analytical solution for the relative deflection $v(s)$. Let the self-weight deflection component be $v_w(s) = -\frac{w}{24EI}(s^4 - 4Ls^3 + 6L^2s^2)$. 

For the proximal section ($0 \le s \le s_F$):
\begin{align}
    v(s) = v_w(s) + \frac{1}{EI} \Bigg[ &-F\left( \frac{s_F}{2}s^2 - \frac{1}{6}s^3 \right) - k_p v'(L) \frac{s^2}{2} \nonumber \\
    &- k_c C_c \left( \frac{s^3}{6L} - \frac{s^2}{4} \right) \Bigg]
\end{align}
For the distal section ($s_F \le s \le L$), applying the continuity conditions yields:
\begin{align}
    v(s) = v_w(s) + \frac{1}{EI} \Bigg[ &-F\left( \frac{s_F^2}{2}s - \frac{s_F^3}{6} \right) - k_p v'(L) \frac{s^2}{2} \nonumber \\
    &- k_c C_c \left( \frac{s^3}{6L} - \frac{s^2}{4} \right) \Bigg]
\end{align}

The resulting system of equations contains unknown boundary values $v'(L)$ and $v(L)$ (which define $C_c$). These can be uniquely determined by substituting $s=L$ into the derived solution $v'(s)$ and $v(s)$.

\subsection{Theoretical Analysis of Stiffness Distribution}

To quantify the stiffness contrast between the intermediate section and the distal end and enable comparison with the experimental measurements in Section V, we define the local equivalent stiffness at each loading position.

The deflection $v(s)$ derived in the previous subsection includes contributions from both self-weight and the applied concentrated load $F$. To evaluate the stiffness associated with the applied load alone, we define $v_0(s)$ as the equilibrium deflection under self-weight with $F=0$, obtained from the same model including the restoring moments of the rods. The additional deflection caused by $F$ is therefore
\begin{equation}
    \Delta v(s) = v(s)-v_0(s).
\end{equation}
The local equivalent stiffness at the loading point $s_F$ is defined as
\begin{equation}
    K(s_F) = \frac{F}{|\Delta v(s_F)|}
           = \frac{F}{|v(s_F)-v_0(s_F)|}.
\end{equation}
Under the linear assumptions of the model, $\Delta v(s_F)$ is proportional to $F$. Thus, $K(s_F)$ is independent of the magnitude of the applied load and characterizes the position-dependent stiffness of the structure.

To interpret this position dependence, we examine how the rod-length constraints resist deformation differently at the intermediate section and the distal tip. First, consider bending with the distal position and orientation held fixed. The intermediate section can still deflect, just as a beam can bow between fixed ends. In this case, $\Delta v(L)=\Delta v'(L)=0$, so the additional rod extensions, $\pm a_0\Delta v'(L)/2$ for the parallel rods and $a_0[\Delta v'(L)/2-\Delta v(L)/L]$ for the convergent rod, vanish in the model. Intermediate displacement can therefore occur through bending without requiring axial extension or compression of the rods. Consequently, the intermediate section remains comparatively compliant when the rods have low bending rigidity.

In contrast, the high distal stiffness can be explained by considering displacement of the distal tip itself. If the tip moves without rotation, the additional extension of the convergent rod becomes $-a_0\Delta v(L)/L$. Allowing distal rotation can reduce this extension, but then causes the parallel rods to extend or compress by $\pm a_0\Delta v'(L)/2$. Thus, distal transverse displacement necessarily involves axial deformation of at least one rod. When the rods have high axial rigidity, their extension and compression remain small under a given load, thereby limiting distal displacement and producing high distal stiffness.

A comprehensive quantitative evaluation of this theoretically predicted stiffness gradient $K(s_F)$, along with a detailed visual comparison against experimental data, will be presented in Section V. As a brief preview, measurements on the physical prototype yielded a minimum stiffness of $0.20\,\text{N/mm}$ near the midpoint and a maximum stiffness of $3.17\,\text{N/mm}$ near the distal tip among the tested loading positions, corresponding to a maximum-to-minimum stiffness ratio of approximately 15.8. This behavior aligns seamlessly with the theoretical distribution derived here, robustly validating the underlying stiffness-gradient mechanism.

\section{EXPERIMENTAL VALIDATION}

\begin{figure*}[t!]
  \centering
  \includegraphics[width=0.95\textwidth]{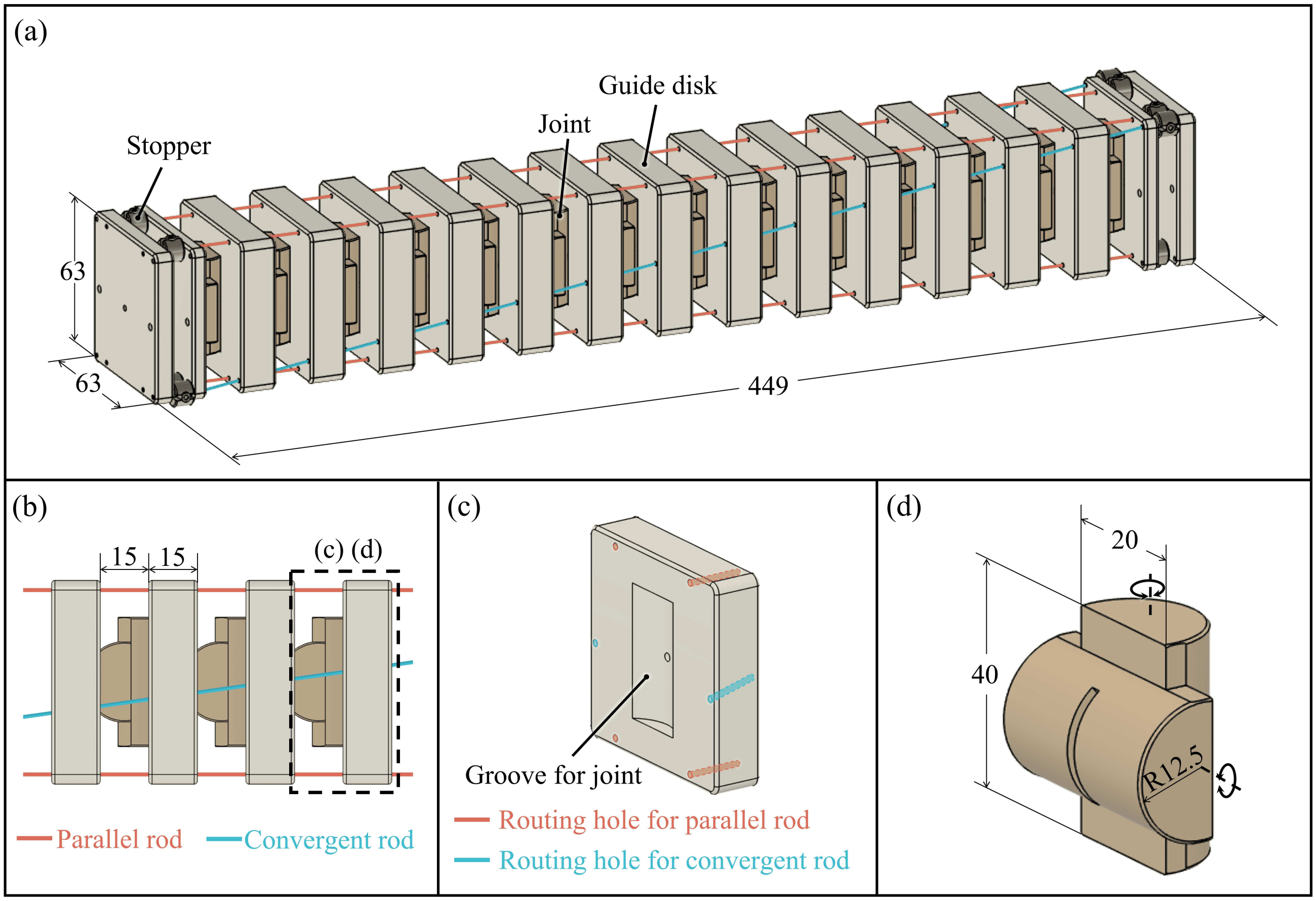}
  \caption{Design and fabrication of the prototype, including guide disks, joints, and rod configuration.}
  \label{prototype} 
\end{figure*}

In this section, we describe the design of the prototype and its evaluation through experiments to verify the effectiveness and theoretical predictions of the proposed structure. Two primary experiments were conducted: motion capture-based shape and trajectory evaluation under static loads, and measurement of the stiffness distribution along the prototype at individual guide disks.

\subsection{Prototype Design}
The overall configuration and side view of the designed prototype are shown in Fig.~\ref{prototype}(a) and (b). The prototype consists of guide disks and joints 3D-printed from PLA resin, and NiTi alloy rods equipped with stoppers for effective length adjustment.
The guide disks (Fig.~\ref{prototype}(c)), sequentially numbered from Disk 0 (at the fixed base) to Disk 14 (at the distal tip), have a central groove for the joint and through-holes for the rods. To avoid interference with the joints positioned along the neutral axis, the fundamental three-rod set (i.e., two parallel rods and one converging rod) was offset laterally from the center plane. However, this single-sided arrangement creates an asymmetric rod distribution, which inherently induces unwanted torsional deformation under loading. To eliminate this torsional effect and ensure structural symmetry, a complementary set of three rods was symmetrically placed on the opposite side, resulting in a total of six NiTi rods arranged across the center plane. By fixing the effective length of each rod using the stoppers at the ends, the prototype can be configured into any shape.
The joint detailed in Fig.~\ref{prototype}(d) employs a 2-DOF structure consisting of two semi-cylindrical parts crossed at 90 degrees back-to-back. This joint fits into the central groove of the disks and enables smooth bending through rolling contact.

\subsection{Motion Capture-Based Shape and Tip Trajectory Evaluation}

\begin{figure}[t!]
\centering
\includegraphics[width=0.95\linewidth]{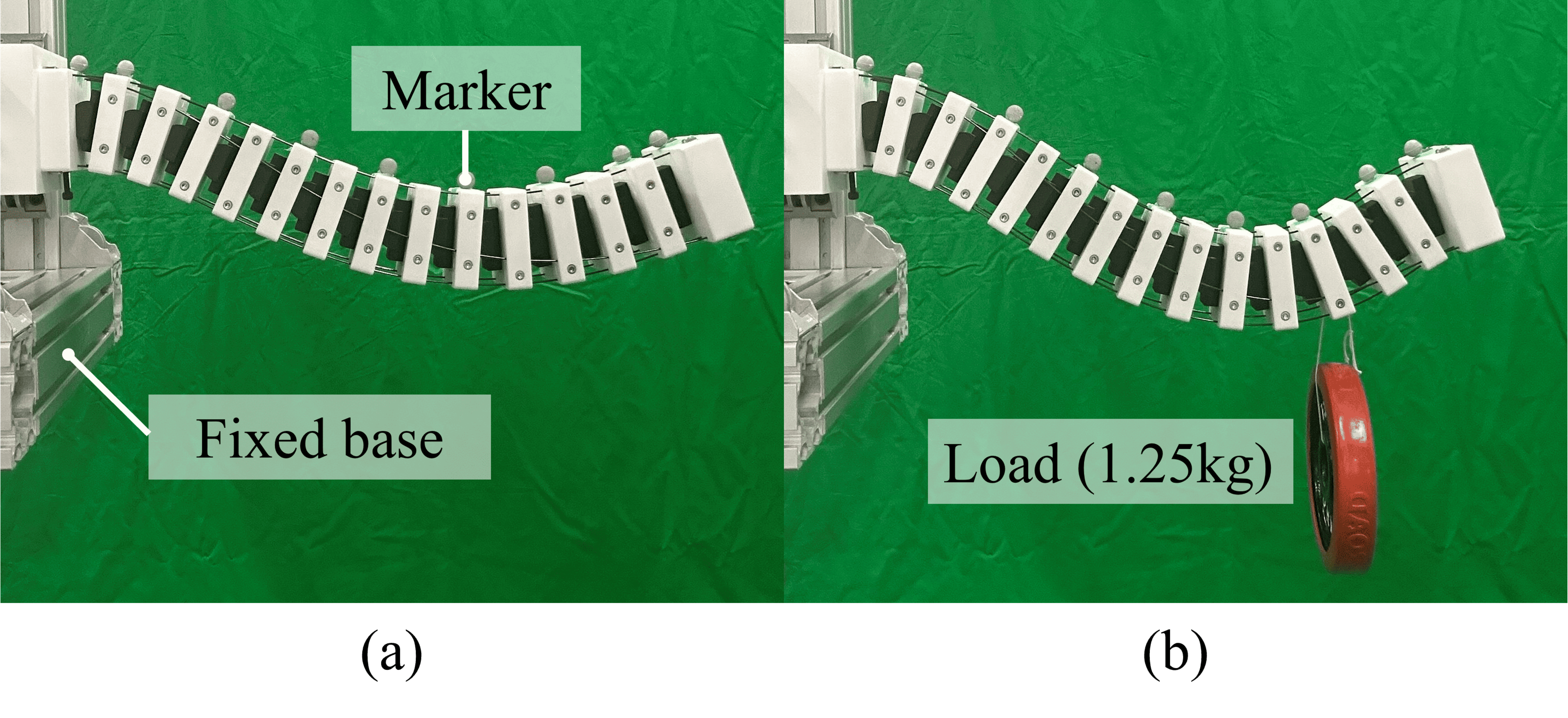}
\caption{Photographs of the motion capture experiment: (a) before loading and (b) after loading a $1.25\,\text{kg}$ weight.}
\label{motioncapture_experiment}
\end{figure}

\begin{figure}[t!]
\centering
\includegraphics[width=0.95\linewidth]{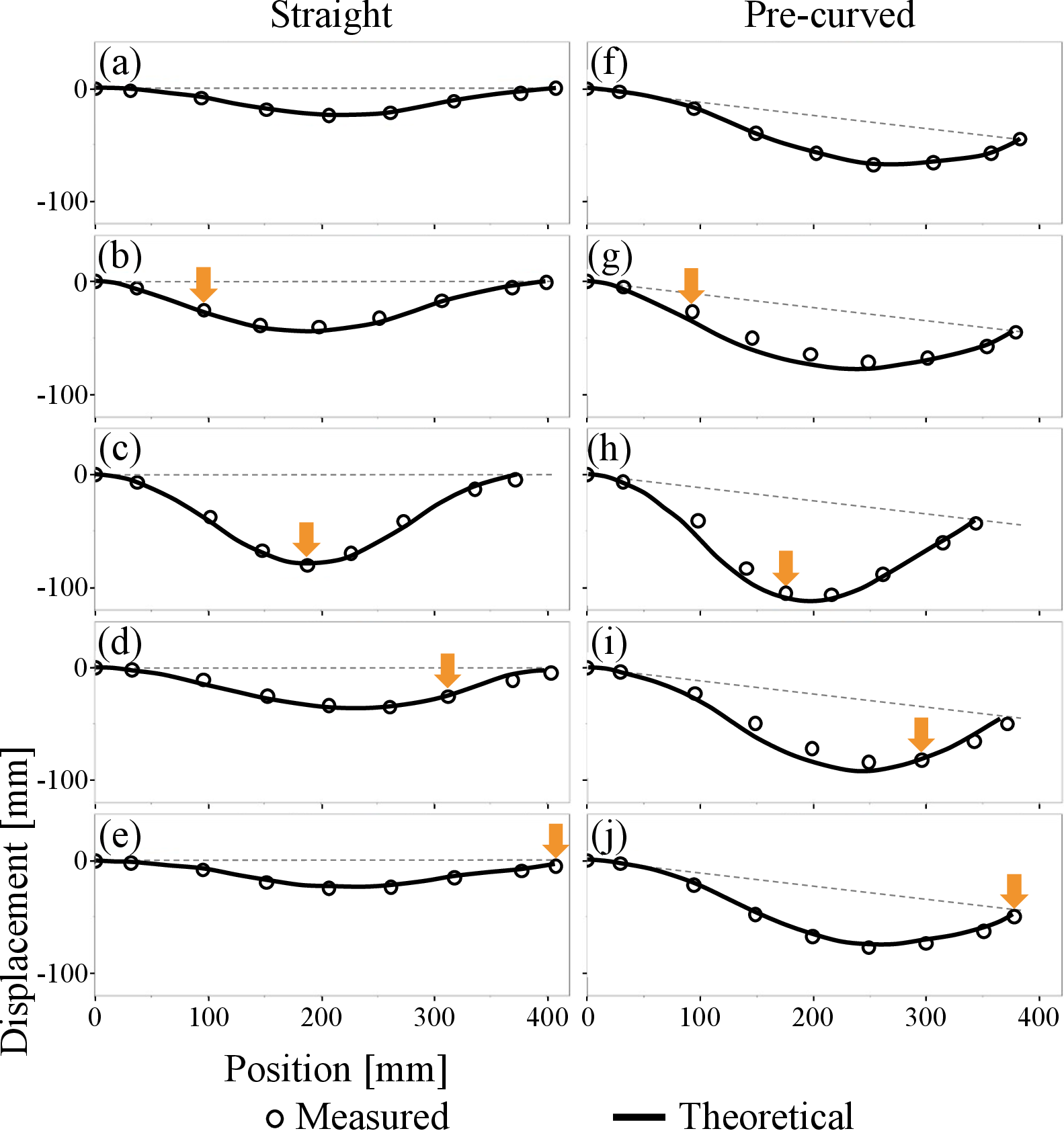}
\caption{Comparison between experimentally measured marker positions and theoretical curves under various loading positions (indicated by orange arrows) for initially straight (a–e) and pre-curved (f–j) configurations. The dashed lines represent the line segments connecting the start and end points of the initial shapes.}
\label{motioncapture}
\end{figure}

\begin{table}[t!]
    \centering
    \caption{RMSE of marker positions and chord angle change under various initial shapes and loading positions.}
    \label{tab:evaluation}
    \begin{tabular}{lcccc}
        \hline
        & \multicolumn{2}{c}{Straight} & \multicolumn{2}{c}{Pre-curved} \\ \cline{2-3} \cline{4-5}
        Loading position & RMSE [\%] & $\Delta \phi$ [$^\circ$] & RMSE [\%] & $\Delta \phi$ [$^\circ$] \\ \hline
        Disk 3  & 0.50 & 0.17 & 1.54 & 0.12 \\
        Disk 7  & 0.77 & 0.70 & 1.64 & 0.50 \\
        Disk 11 & 0.62 & 0.68 & 1.77 & 0.85 \\
        Disk 14 & 0.28 & 0.84 & 0.42 & 0.87 \\ \hline
    \end{tabular}
\end{table}

To validate the kinematic and static mechanics models developed in the previous sections, we conducted motion capture experiments using a fixed-base prototype. These tests were performed with the total rod lengths kept constant under two distinct initial configurations: an initially straight shape and a pre-curved shape. A $1.25\,\text{kg}$ weight was suspended from four different loading points (Disks 3, 7, 11, and 14) one by one. To record the backbone deformation shapes under these conditions, a total of nine optical markers were placed along the prototype as illustrated in the experimental photographs (Fig.~\ref{motioncapture_experiment}).

The parameter values used in the static model are listed in Table~\ref{tab:model_parameters}. The total length $L$ and the geometric parameter $a_0$ were measured directly from the prototype. The self-weight per unit length $w$ was calculated as $w=W/L$, where $W$ is the measured total weight of the prototype. The bending rigidity of a single NiTi rod, $(EI)_r$, was obtained from a bending test, and the equivalent bending rigidity of the six-rod prototype was calculated as $EI=6(EI)_r$. The axial rigidity of a single rod was calculated using the circular cross-section relation $(EA)_r=16(EI)_r/d^2$, and both $E_pA_p$ and $E_cA_c$ were set equal to $(EA)_r$. Here, $d$ denotes the rod diameter.

\begin{table}[t!]
    \centering
    \caption{Parameter values used in the static model.}
    \label{tab:model_parameters}
    \small
    \begin{tabular}{lll}
        \hline
        Parameter  & Value & Unit \\ \hline
        $L$ & $405$ & $[\mathrm{mm}]$ \\
        $a_0$ & $28.5$ &  $[\mathrm{mm}]$  \\
        $w$ & $1.4\times10^{-2}$ & $[\mathrm{N/mm}]$  \\
        $EI$ & $7.53\times10^{4}$ & $[\mathrm{N\,mm^2}]$  \\
        $E_pA_p$, $E_cA_c$ & $1.39\times10^{5}$ & $[\mathrm{N}]$  \\ \hline
    \end{tabular}
\end{table}

Fig.~\ref{motioncapture} compares the measured marker positions with the predicted deformed profiles. (a) and (f) show the initially straight and pre-curved configurations, respectively. (b)--(e) and (g)--(j) show the corresponding loaded configurations, with loads applied at Disks 3, 7, 11, and 14. Additionally, Table~\ref{tab:evaluation} summarizes the marker-position root mean square error (RMSE), expressed as a percentage of the total length, and the end-to-end angle change $\Delta\phi$ defined in Section II for all experimental conditions.

The marker-position RMSE remained below 2\% of the total length for all tested conditions, indicating agreement between the measured and predicted profiles. Furthermore, the change in the end-to-end chord angle, $\Delta\phi$, remained below $1^\circ$, supporting the approximate preservation of the direction from the base to the distal tip despite substantial intermediate deformation.

\subsection{Stiffness Distribution Measurement and Validation}

\begin{figure}[t!]
\centering
\includegraphics[width=0.95\linewidth]{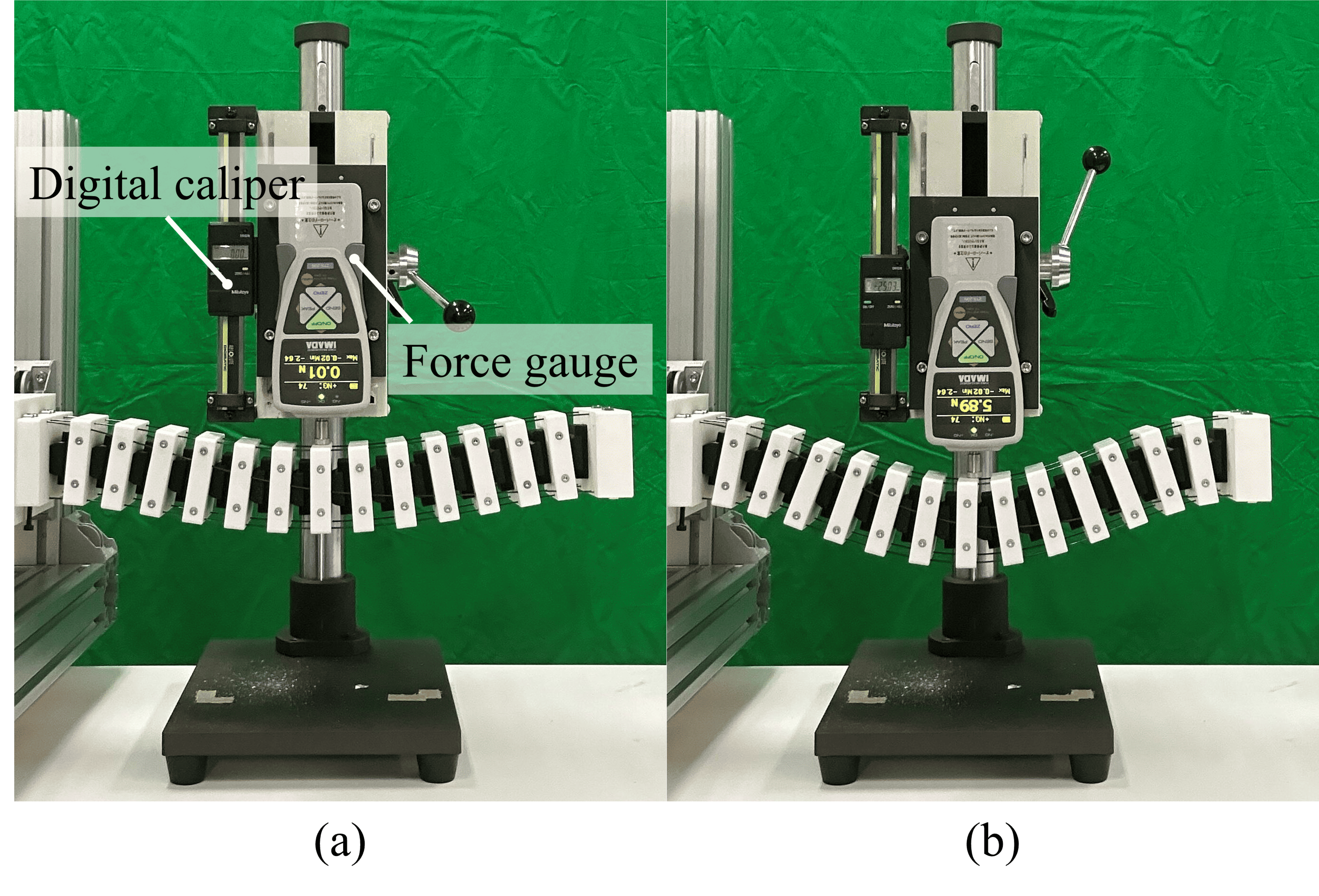}
\caption{Photographs of the stiffness measurement: (a) before pushing and (b) after pushing a guide disk using a force gauge equipped with a digital caliper.}
\label{stiffness_experiment}
\end{figure}

\begin{figure}[t!]
\centering
\includegraphics[width=0.95\linewidth]{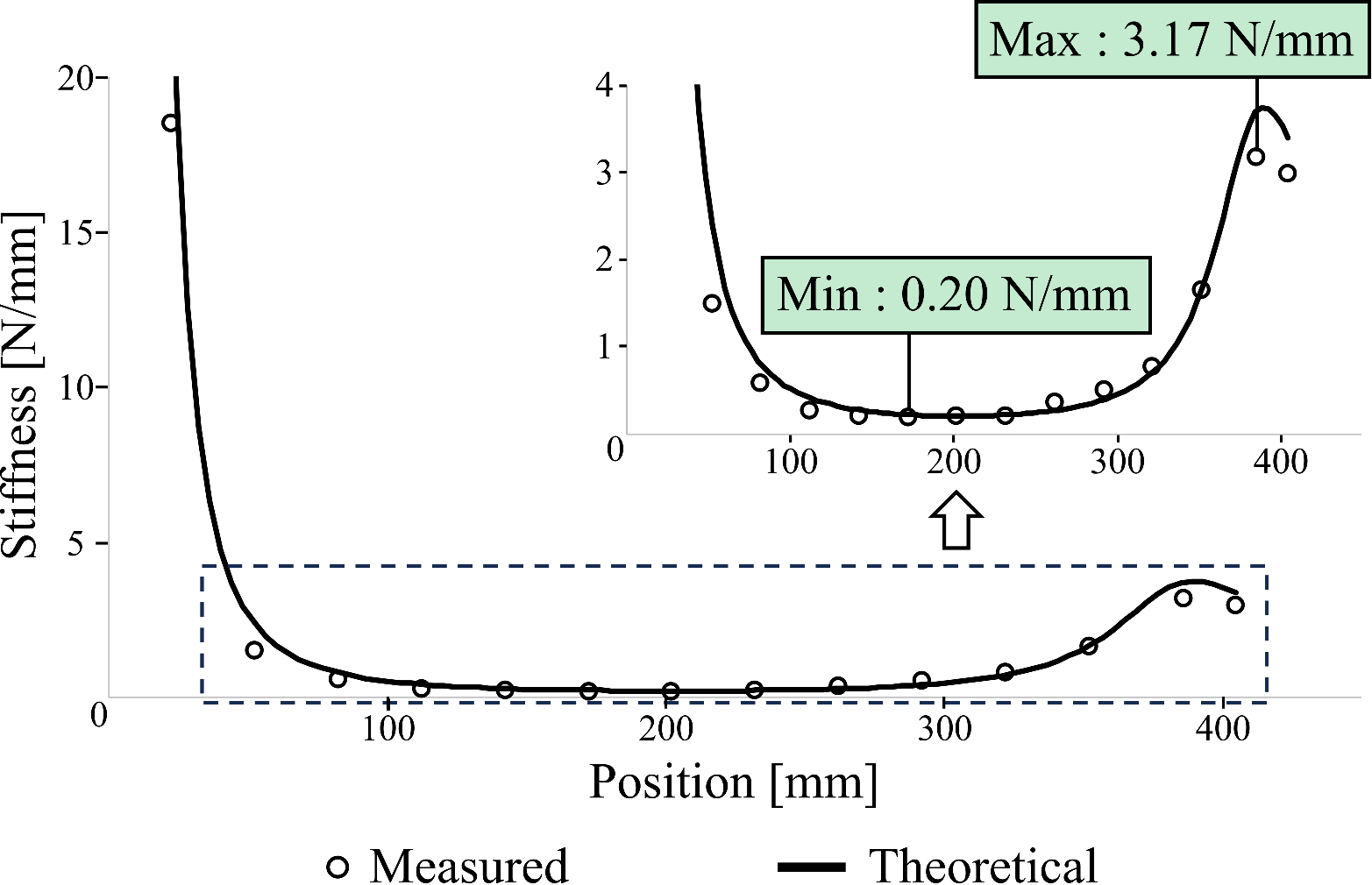}
\caption{Comparison of measured and theoretical stiffness distributions along the structural position, with an inset showing a magnified view of the region enclosed by the dashed box.}
\label{stiffness}
\end{figure}

To quantitatively evaluate the stiffness distribution along the prototype, we conducted stiffness measurement experiments. Fig.~\ref{stiffness_experiment} shows photographs of the experiment. With the base of the prototype fixed, each guide disk (Disks 1–14) was tested individually. A load was applied to each disk using a force gauge and gradually increased. During loading, the applied force and corresponding displacement were recorded at three or four points. At each loading point, the displacement was measured relative to the equilibrium position before applying the force-gauge load. The local equivalent stiffness was obtained as the slope of a linear fit to the applied force versus the additional displacement magnitude. To ensure measurement reliability, each test was repeated three times at each location, and the average stiffness was adopted as the representative value. 

Fig.~\ref{stiffness} presents a comparison between the experimentally measured stiffness values at each disk and the theoretical stiffness distribution function $K(s_F)$ derived in Section~IV. The experimental data show strong agreement with the overall theoretical profile $K(s_F)$, thereby validating the formulation and accuracy of the proposed static mechanics model.

Next, we compare the measured stiffness values in the distal and intermediate sections. Here, Disk~1 is excluded from the comparison because it is located near the base. Within this comparison range, the stiffness reaches a minimum of approximately $0.20\,\mathrm{N/mm}$ at Disk~6 (located $172.5\,\mathrm{mm}$ from the base) and a maximum of approximately $3.17\,\mathrm{N/mm}$ at Disk~13 near the distal end (located $386.5\,\mathrm{mm}$ from the base). The ratio between these stiffness values is approximately 15.8, demonstrating a pronounced stiffness gradient with substantially higher stiffness in the distal section than in the intermediate section. Note that error bars representing the standard deviation of the three measurements are omitted because they are smaller than the data markers.

\section{ACTUATED CONTINUUM ROBOT}
In this section, we describe the development and experimental demonstration of an actuated extensible robot arm applying the distal-stable beam principle.

\begin{figure*}[t!]
  \centering
  \includegraphics[width=0.95\textwidth]{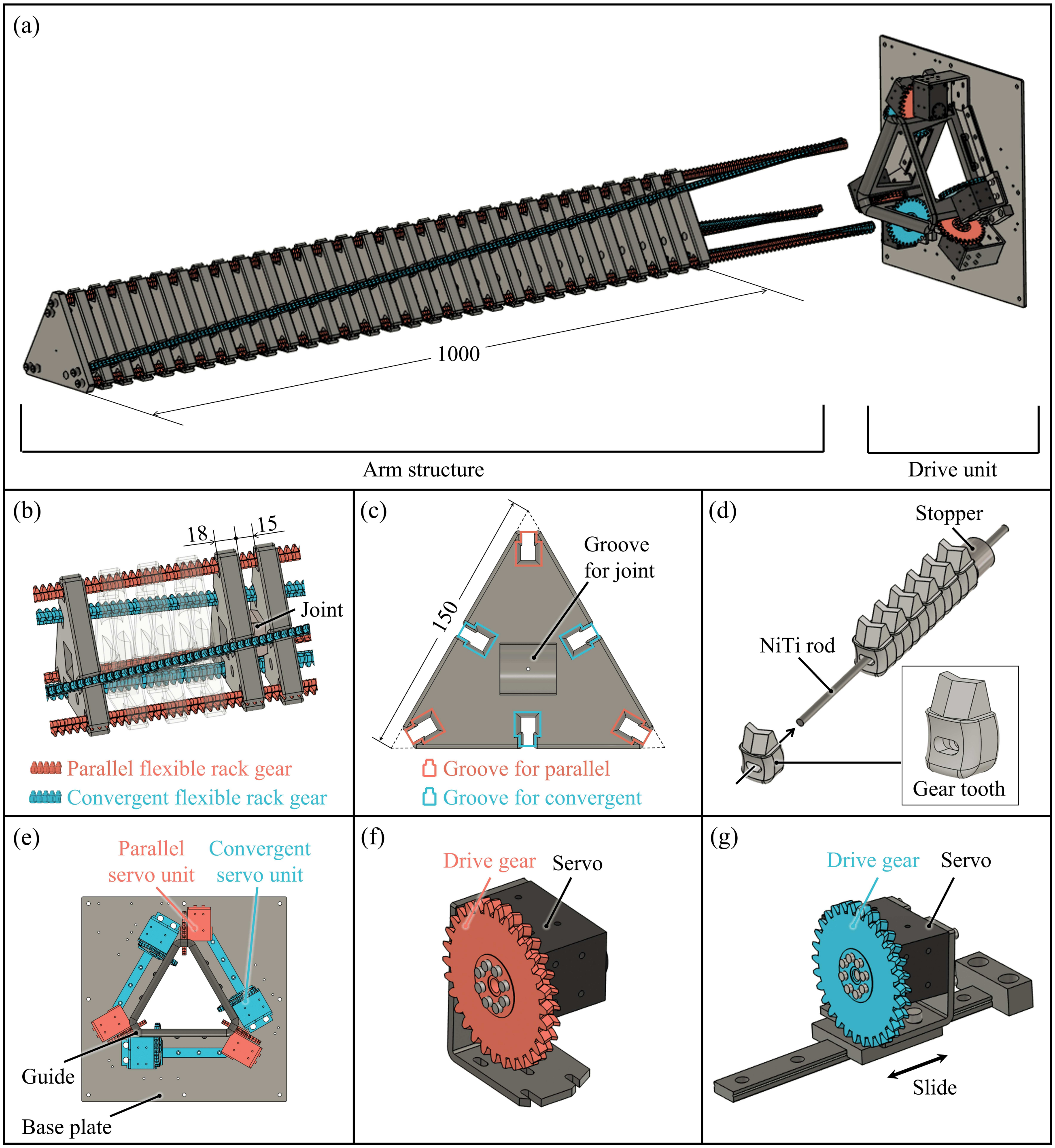}
  \caption{Design of the continuum robot incorporating the proposed distal-stable beam structure.}
  \label{robot} 
\end{figure*}

\subsection{Robot Design}
To operate the robot while maintaining the distal-stable beam structure, we adopted an extension mechanism inspired by a woodpecker's tongue~\cite{10313930}. This mechanism achieves large extension by sliding the entire arm axially. The developed robot (Fig.~\ref{robot}(a)) consists of two modules: the robot arm with the proposed beam structure and the base drive unit. The arm is composed of guide disks, rolling contact joints, and six flexible rack gears (three parallel, three convergent) for power transmission, all fabricated using 3D printing with PLA resin. The drive unit realizes arm extension and bending by sliding each rack gear individually.

The cross-sectional structure of the arm is shown in Fig.~\ref{robot}(b) and (c). The guide disks are based on an equilateral triangle, with a groove for the joint in the center, grooves for parallel rack gears near the vertices, and grooves for convergent rack gears along each side. The rack gears passing through these grooves have a NiTi rod core and multiple connected gear teeth parts (Fig.~\ref{robot}(d)). A saddle-joint shape was adopted for the contact surfaces of each tooth to suppress relative rotation around the central axis. The drive unit (Fig.~\ref{robot}(e)) consists of a guide and parallel/convergent servo units. The guide supports the arm near the base, and in the servo units (Fig.~\ref{robot}(f), (g)), the driving gears mesh with and slide the rack gears to actuate the arm. Notably, the convergent servo unit includes a mechanism allowing the driving gear to translate following the position of the convergent rack gear.

\subsection{Demonstration}

\begin{figure*}[t!]
\centering
\includegraphics[width=0.95\textwidth]{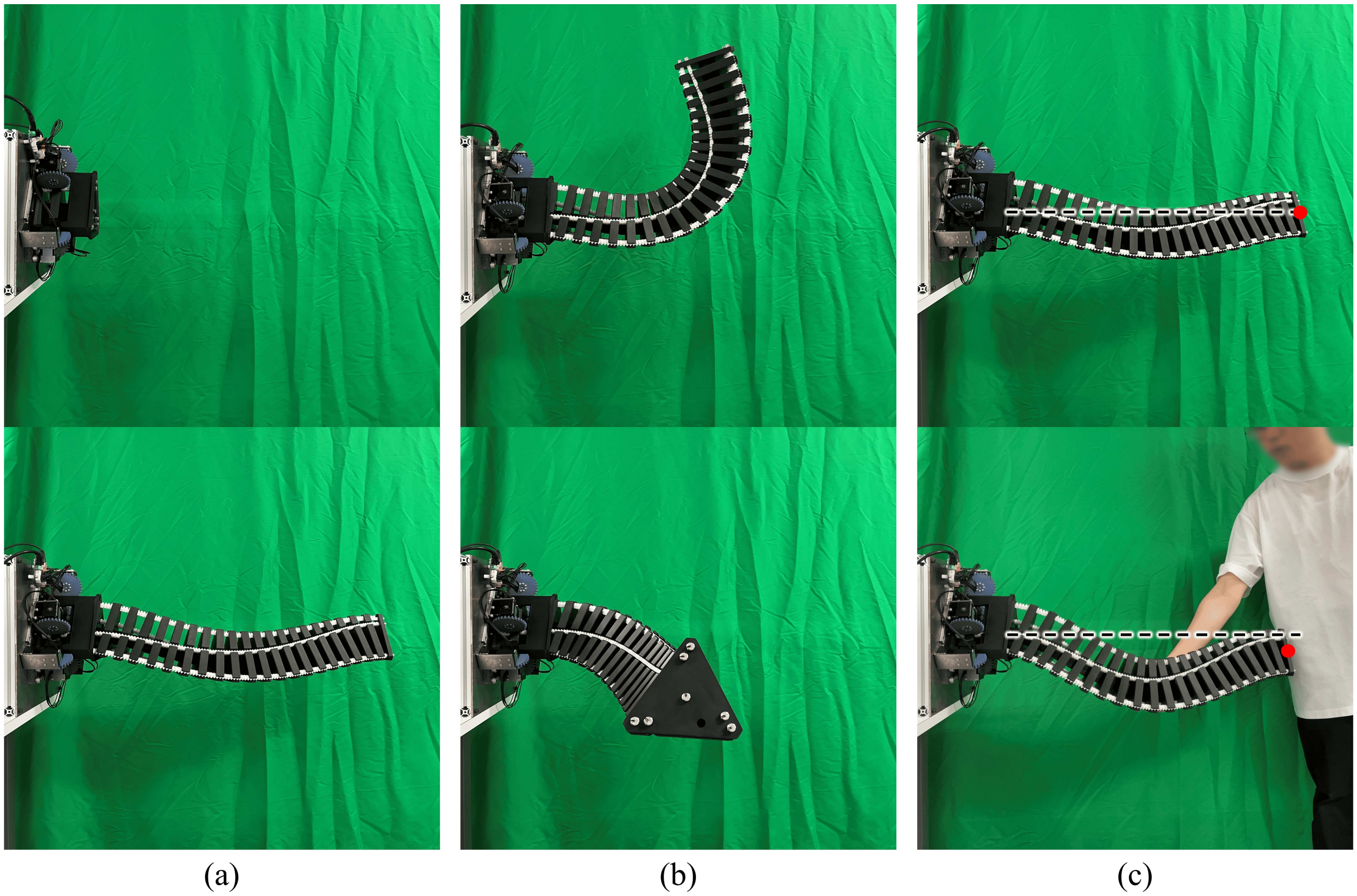}
\caption{Experimental demonstration of (a) extension, (b) bending, and (c) distal pose preservation in the robot.}
\label{demo}
\end{figure*}

To evaluate the performance of the fabricated robot, we conducted two main demonstrations.

In the first validation, actuator control demonstrated that basic continuum robot performance—extension (Fig.~\ref{demo}(a)) and 2D bending (Fig.~\ref{demo}(b))—could be performed smoothly. This proves that active deformation is possible while freely changing the total length using the flexible rack gear system.

In the second demonstration, the driving gears were locked to constrain the effective rack-gear lengths, and external forces were applied to the intermediate section. Substantial intermediate deformation was observed with limited changes in distal position and orientation, qualitatively demonstrating distal stability in the actuated system (Fig.~\ref{demo}(c)).

\section{CONCLUSIONS}
In this paper, we proposed a novel structural primitive, the Distal-Stable Beam, which achieves simultaneous compliance and distal rigidity. For a configuration of two parallel rods and one convergent rod, we derived preservation of the distal orientation and established conditions for approximate straight-line tip motion through a bound on the end-to-end angle change. Furthermore, we formulated a comprehensive static mechanics model incorporating the finite axial rigidity ($EA$) of the rods to capture the load-displacement behavior and spatial stiffness distribution. Through numerical simulations, motion capture-based kinematic evaluations, and empirical stiffness experiments, we verified that the proposed structure maintains distal posture under large deformation while exhibiting a dramatic stiffness gradient, with distal stiffness significantly higher than that of the intermediate section. We also demonstrated that this principle can be extended to an actuated continuum robot, enabling both extensibility and steerability while preserving distal stability.

The proposed mechanism represents a new approach to resolving the long-standing trade-off between softness and rigidity in continuum robotics. Unlike conventional methods relying on active stiffness modulation, the Distal-Stable Beam achieves this property passively through geometry, suggesting a new design paradigm for safe and precise robotic systems. Although demonstrated here as a robotic arm, the mechanism itself is fundamentally passive and can be applied as a general structural element, indicating broad potential across various applications beyond robotics.

Future work will investigate how the number and spacing of guide disks, torsional constraints, friction, and clearance affect the agreement between the idealized model and the physical structure. Quantifying these effects will help establish design guidelines for preserving distal stability across different geometries and scales.

\bibliographystyle{IEEEtran}  
\bibliography{reference}     
\end{document}